\documentclass[conference]{IEEEtran}
\usepackage{times}

\usepackage[numbers]{natbib}
\usepackage{multicol}
\usepackage[bookmarks=true]{hyperref}
\usepackage{graphicx}
\usepackage{amsmath,amssymb}
\usepackage{xcolor}

\begin{document}

\title{Hear the Contact: Retargeting Human Hand Motion\\and Sound to a Dexterous Robot Hand\\with an Acoustic World Model}

\author{\authorblockN{Ruochen Hou and Dennis W.~Hong}
\authorblockA{Robotics and Mechanisms Laboratory (RoMeLa)\\
Department of Mechanical and Aerospace Engineering\\
University of California, Los Angeles, CA 90095, USA\\
Email: \{houruochen, dennishong\}@ucla.edu}}



%

\maketitle

\begin{abstract}
Manipulation research asks robots to move objects. In skills such as the tapping, knocking and scratching of ASMR,
the object stays in place and the outcome is the sound the hand makes on it.
Retargeting such a skill to a robot hand by motion alone fails: a robot hand of different size moves like the human
hand but touches with the wrong part, at the wrong time, or not at all, and the stationary object reveals none of it.
The missing contact information is in the sound. Every contact makes the object vibrate, so one inexpensive microphone
captures contact information from anywhere on the hand, including the nails and the finger joints, where tactile
sensors do not reach and cameras blur the contact.
We propose to retarget with two references at once, the motion of the human hand and the sound it made: the robot hand
moves as the human hand does and must produce the same sound, so the sound corrects the contacts that motion alone gets
wrong.
To predict the sound of a robot contact, we learn an acoustic world model from human demonstrations. It takes a
hand-independent description of the contact and a short sound signature of the object, so it transfers to the robot
hand, and to a new object after a few taps.
A planner then finds arm and hand motion that follows the demonstration and whose predicted sound matches the
recording, first by gradient-based planning through the model, then by sampling-based predictive control (MPPI) in
a physics simulator.
In simulation, on 630 clicks and taps of test demonstrations, a robot that follows the hand motion alone touches the
object in time for 13\% of them; with the recorded sound as a second reference it does so for 91\%, and its contacts
sound like the demonstration. In a hardware experiment (Fig.~\ref{fig:demo}) involving a sequence of 48 nail clicks across three objects, following the hand motion alone produces only 2 clicks, whereas the gradient-based plan produces 40. After MPPI refinement, the robot successfully produces all 48 clicks, 47 of them with the correct nail contact.
\end{abstract}

\section{Introduction}
\label{sec:intro}

Manipulation research mostly asks a robot to move things: to pick, place, turn or assemble objects. Success is judged
by where the objects end up. Some hand skills have a different goal. In ASMR performances a person taps, knocks and
scratches everyday objects, and the objects stay where they are: what the hand produces is a sound. The
outcome is decided by where the hand touches, with which part, how fast and how hard, and by how it moves on the
surface. We study how a robot hand can learn such skills from human demonstrations, which extends manipulation from
moving objects to making sound.

Learning from a human demonstration starts with \emph{retargeting}: the recorded hand motion is converted to a hand of
another shape. Existing methods define the target geometrically. Kinematic retargeting copies the pose: the robot's
fingertips, joint angles or key-point vectors follow the human's as closely as its body allows
\cite{handa2020dexpilot,qin2023anyteleop}.
Physics-based methods track the motion of the manipulated object, together with the pose of the hand, in a simulator
\cite{pan2025spider,paliwal2026doasido,mandi2026dexmachina,li2025maniptrans}. Neither is enough for a skill whose outcome is a sound. The object does
not move, so tracking it constrains nothing, and what remains is the motion of the hand. Following the hand's motion
is the right start, but it does not settle the contact. A robot hand differs from the
demonstrator's in finger length, thickness, nails and speed, so a motion that copies the pose to within a centimeter
can touch with the wrong part of the finger, at the wrong time, or miss the surface. Our tests show this:
without the sound, a kinematic retargeting baseline and our own planner touch the object in time for about one in
five of the demonstrated strikes or fewer (Section~\ref{sec:eval}).

What is missing is information about the contact, and contact is hard to observe. A fingertip that closes at 0.3 to 0.6\,m/s travels 10 to 20\,mm between two
frames of a 30\,Hz camera, and the touching part is often hidden by the finger itself.
Tactile sensors cover the fingertips and sometimes the palm, but not the nails or the backs of the finger joints, and
a demonstrator's bare hand carries none. Every contact, however, makes the object vibrate, and the vibration is heard as
sound. One microphone, an inexpensive sensor, covers the whole hand, the human's as well as the robot's. It times every strike to the
millisecond, and the tone tells which part struck: in our recordings a nail click carries 8.6\,dB more energy in the
treble than in the low-mid band, a tap with the finger pad 5.1\,dB less and a knock with the knuckle 24.7\,dB less.

We therefore retarget with two references at once: the motion of the human hand, and the sound it made. The robot hand
moves as the human hand moves, and at the same time it must produce the sound of the demonstration. The two references
do different jobs. The motion says where the fingers go. The sound says what each contact must be: when it happens,
which part of the finger makes it, and how hard. Where following the motion alone would leave the robot's finger a few
millimeters short of the surface, late, or on its pad where the human used the nail, the sound error shows it, and the
optimization corrects the motion until the contact is right. Sound is the contact supervision that motion retargeting
lacks.

Using the sound this way needs a model that says what a given robot contact would sound like, and there are no
recordings of the robot to learn it from. We learn an \emph{acoustic world model} from the human demonstrations alone
and make it apply to the robot through its interface. Its input is not a hand pose but a geometric description of
the contact that both hands share: which part of which finger is how far from the surface, how fast it closes in and
slides, and whether a nail or skin leads. The object enters only through a short sound signature
measured from a few taps, so the model never learns object identities and can be used on a new object after
tapping it. A planner then searches for arm and hand motion that follows the demonstration and whose predicted sound
matches the recording, first by gradient-based planning through the model and then by refinement with sampling-based
predictive control (MPPI) in a physics simulator.

\noindent\textbf{Contributions.}
(i) Retargeting of human hand demonstrations with the hand motion and the contact sound as joint references, in which
the sound supplies the contact information that vision and geometry do not. To our knowledge this is the first use of
sound in retargeting hand motion to a robot hand.
(ii) An acoustic world model conditioned on a hand-independent contact description and on an object sound
signature, trained on human demonstrations and applied to a robot hand and to unseen objects.
(iii) A two-part planner for a 7-DoF arm with a 17-DoF tendon-driven hand with nails: gradient planning through the
acoustic model, followed by MPPI refinement in physics.

\noindent\textbf{Claims we test.}
(C1) A sound model that takes contact as its input predicts the sound of held-out demonstrations, and of new objects
after a few taps.
(C2) Adding the sound reference, that is the timing of the contacts and the sound error, gives more correct robot
contacts than following the hand motion alone.
(C3) The acoustic model adds to the timing alone: the contacts sound like the demonstration, and for knocks more of
them are made.
Section~\ref{sec:eval} reports the evidence so far, in simulation except for one hardware experiment (Fig.~\ref{fig:demo}).

\section{Related Work}
\label{sec:related}

\noindent\textbf{Retargeting human hand motion.}
Kinematic methods match fingertip or key-point vectors between the human and the robot hand
\cite{handa2020dexpilot,qin2023anyteleop}. Physics-based methods make the simulated robot follow the object's motion,
with the hand's motion as a guide, by sampling-based optimization \cite{pan2025spider,paliwal2026doasido} or
reinforcement learning \cite{mandi2026dexmachina,li2025maniptrans}. Closest to our work are methods with contact as an
explicit target, taken from a reconstruction of the video \cite{ren2026c2dex}, from re-executing the demonstration in
a simulator \cite{yang2026contactanchored}, or from the distance between reconstructed hand and object
\cite{pan2025spider,mandi2026dexmachina}. In all of them contact is derived from geometry, which is least reliable at
the moment of contact, and none uses sound. We keep the hand motion as a reference and add the recorded sound, which
carries the contact information directly.

\noindent\textbf{Sound for contact in robot manipulation.}
Sound is an established contact signal for a robot's own sensing: contact microphones give a policy a touch-like
input \cite{li2022seehearfeel,liu2024maniwav,mejia2024hearingtouch} or let a hand perceive what it taps
\cite{liu2024sonicsense}, and a policy can react to sound \cite{nie2026hear} or predict it ahead
\cite{zhang2025audiowm}.
\citet{thankaraj2023aurl} choose the parameters of a motion primitive, for an arm that swings a tool, from a desired
sound; there is no hand, no motion to follow and no human demonstration. We use the sound of the \emph{human demonstration} to supervise the contacts of
the \emph{robot hand} while its motion is retargeted, through a forward model of contact sound that needs no recordings
of the robot.

\noindent\textbf{Models of contact sound.}
Modal synthesis excites an object's modes, with fixed frequencies and decays, by the contact force
\cite{vandendoel2001foley}. \citet{gao2022objectfolder2} compute the modes from an object's
mesh and train a network for the gains at each contact location; \citet{owens2016visually} predict the sound of hitting
and scratching from silent video. We keep the modal split, measure the object's signature from a few taps, predict the
excitation from a contact description shared by human and robot hands, and use the model as a differentiable objective
inside a planner.

\section{Method}
\label{sec:method}

\subsection{Data collection and processing}
\label{sec:setup}

\begin{figure}[t]
\centering
\includegraphics[width=0.46\linewidth]{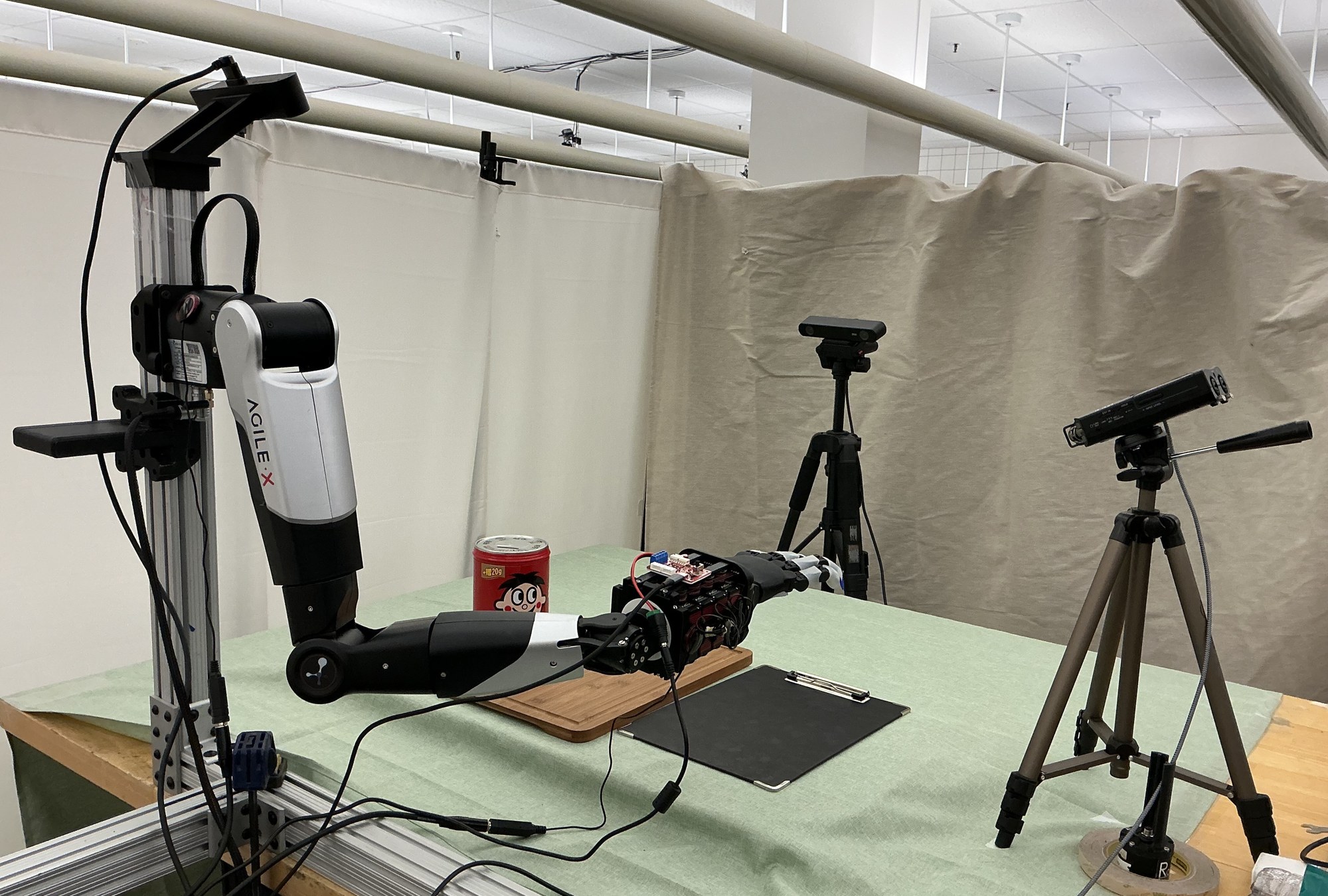}
\caption{The station of the demonstrations, which the simulation models: the 7-DoF arm with the dexterous hand (left),
one stereo camera above the arm's base and one across the table, the audio recorder on the tripod at the right, and
the tin, bamboo board and clipboard of Fig.~\ref{fig:demo} on a cloth over a foam pad.}
\label{fig:setup}
\end{figure}

\noindent\textbf{Recording.} A demonstrator makes sounds with the right hand on rigid everyday objects that lie on a
table: clicks with a fingernail, taps with the finger pad, knocks with the backs of the finger joints, and scratches
(Fig.~\ref{fig:setup}). The four fingers wear 3D-printed artificial nails of known shape, 22\,mm long at the index
finger; the thumb wears none. Two stereo cameras (Stereolabs ZED 2i, $1920\times1080$, 30\,Hz) see the hand from above
on the robot's side and from behind the demonstrator. A portable recorder (TASCAM DR-40X) on a tripod at the side of
the table, 0.5 to 0.9\,m from the objects, captures the sound at 48\,kHz. Video and audio are aligned by their time
stamps after correcting the recorder's clock drift.

\noindent\textbf{Data.} Set A has 8 objects (a bamboo board, a clipboard, a steel board, two plates, a metal tin, a
drinking glass and a glass measuring cup): 73\,min of recordings, of which 52\,min are usable, with 4{,}577 contact
sounds. Set B has 6 other objects (two cardboard boxes,
two ceramic cups, a book and a tablet), 22 usable minutes with 1{,}342 taps, and is used only for testing.

\noindent\textbf{Tracking.} The objects' shapes are known as meshes, and their 6-DoF poses are tracked in the upper
camera with FoundationPose \cite{wen2024foundationpose}. WiLoR \cite{potamias2025wilor} reconstructs the hand in each
camera; we fix the hand's shape to a model of the demonstrator's hand and triangulate the key points from the two views,
whose viewing rays meet within 3 to 5\,mm. The result is 8 points per finger in 3D, from the base knuckle to the nail tip.

\noindent\textbf{Robot.} The robot is a 7-DoF arm (AgileX NERO) carrying a right ORCA v2 hand \cite{christoph2025orca},
a tendon-driven hand with a wrist joint and 16 finger joints, driven by 17 Feetech servos; its four fingers wear nails of
the same design, in one
of three lengths (12, 17 or 22\,mm at the index finger; the longest is the demonstrator's). The output of retargeting
is a joint trajectory $q_{1:T}$, $q_t \in \mathbb{R}^{24}$, at the video rate. Every contact is expressed in the frame
of the object it lands on, so the objects need not lie where they lay in the demonstration.

\subsection{Contact description}
\label{sec:contact}
For each finger $f$ and frame $t$ we compute a vector $c_{f,t}$ that describes the finger's relation to the nearest
object surface: the gap between the surface and three regions of the finger (its end, its middle and its base), the
speed at which each gap closes, the speed of sliding along the surface, and whether the nail or the skin of the
finger's end is nearer.
The same function computes $c$ for the human hand, from the tracked points, and for the robot, from its forward
kinematics and the true shapes of its pads and nails. Because the cameras read a gap of about 4\,mm at a real contact,
that offset is added to the robot's gap. This description is the only interface between hand and sound model, and it
is what allows a model trained on a human hand to be evaluated for a robot hand with other finger lengths and nails.

\subsection{Acoustic world model}
\label{sec:model}
\noindent\textbf{Sound representation.} The recording is reduced to the log power in $B=40$ frequency bands between
150\,Hz and 20\,kHz, at four hops per video frame (8.3\,ms), giving the target $y_t \in \mathbb{R}^{4\times B}$.

\noindent\textbf{Object sound signature.} An object is represented by how it sounds when tapped, measured from a few
recorded nail taps: a \emph{band signature} of 80 numbers, the spread of a tap's energy over the 40 bands in its first
21\,ms and by how many dB each band has fallen 10\,ms later, and a list of $K$ ringing modes with frequency $\omega_k$,
decay rate $d_k$ and typical strength $a_k$. Our objects lie on a foam pad and ring for only 5 to 25\,ms, and for them
the band signature carries most of what tells objects apart; with the mode list alone the model was no better than
with no object information. The network is never given the identity of an object, only the signature of the object
each finger is at. A new object is added by tapping it; no weights change.

\noindent\textbf{Model.} Following the modal view of impact sound \cite{vandendoel2001foley,gao2022objectfolder2}, the
object fixes the frequencies and decays of its modes and the contact decides how strongly each is excited. A recurrent
network per finger, with weights shared by the fingers, reads the last 8 frames of $c_{f,t}$ together with an embedding
of the band signature and outputs, for every hop $h$, a contact embedding $u_{f,h}\in\mathbb{R}^{D}$ and a non-negative
noise spectrum $n_{f,h}\in\mathbb{R}^B$ that covers the impact burst and scratching. One small network, shared by all
modes of all objects, embeds each mode from $(\omega_k, d_k, a_k)$ into $v_k$. The excitation of mode $k$ and its
energy are
\begin{align}
e_{f,h,k} &= \mathrm{softplus}\!\left(u_{f,h}^{\top} v_k/\sqrt{D} + b\right), \\
E_{f,h,k} &= \rho_k\, E_{f,h-1,k} + e_{f,h,k},
\end{align}
where $\rho_k$ is the decay of mode $k$ over one hop, taken from the signature, so a ring carries over from hop to hop
at the object's own rate. The predicted power in band $b$ sums the modes that fall into the band and the noise, over
the fingers:
\begin{equation}
\hat{y}_{h,b} = \tfrac{1}{2}\log_{10}\Big(1 + \sum_{f}\big(\textstyle\sum_{k \in b} E_{f,h,k} + n_{f,h,b}\big)\Big).
\end{equation}
The model is pretrained on simulated strikes on objects of ObjectFolder~2.0 \cite{gao2022objectfolder2} and then
trained by regression on 31\,min of the recordings, with whole 20\,s blocks held out for validation and testing.

The model has no binary contact variable: predicted loudness rises smoothly as the gap closes and with the closing
speed, which makes the prediction differentiable with respect to the hand's motion.

\subsection{Sound-matched gradient planning}
\label{sec:plan}
\noindent\textbf{References.} The planner has two references. The \emph{motion reference} is the trajectory of the
human hand's points, expressed relative to the objects they act on. The \emph{sound reference} is the recording
$y_{1:T}$, and it enters in two ways. First, it gives the \emph{strike schedule}: a strike is a frame in which the
recording rises 10\,dB above the frame before, and at that time $t_i$ the cameras tell which part of which finger was
closing on a surface, and the place $p_i$ on the object. The sound says \emph{when}; the cameras say which part and
where. Second, the acoustic model predicts the sound of the robot's own contacts, and the \emph{sound error} against
the recording says how hard each contact must be and what it must sound like. Section~\ref{sec:eval} separates the two.

\noindent\textbf{Objective.} The planner minimizes over the whole trajectory
\begin{equation}
\min_{q_{1:T}}\; \mathcal{L}_{\text{motion}} + w_s\,\mathcal{L}_{\text{sound}} + w_c\,\mathcal{L}_{\text{strike}}
+ \mathcal{L}_{\text{robot}} .
\end{equation}
$\mathcal{L}_{\text{motion}}$ keeps the robot's nails at the motion reference while a finger is within about 2\,cm of
an object, and the finger joints near those of a first solution in which a free-floating robot hand is fitted to the
demonstration.
$\mathcal{L}_{\text{sound}} = \sum_t \lVert \hat{y}_t(c(q)) - y_t \rVert^2$ compares the sound the acoustic model
predicts for the robot's own contact description with the recording.
$\mathcal{L}_{\text{strike}}$ asks that at each $t_i$ the demonstrated part of the robot's finger reaches the surface
at $p_i$, 1.5\,mm below it so that a position-controlled finger really strikes, and that the nail lands before the
skin where the nail made the strike.
$\mathcal{L}_{\text{robot}}$ holds joint speeds under their limits (30\,deg/s for the arm) and arm accelerations under
the limits stored in the real arm, and keeps the robot out of table, pad and objects, the palm facing the surface and
the thumb clear of it.
The 7 arm joints, the wrist and the 16 finger joints are optimized together by 400 gradient steps from the first
solution; $\mathcal{L}_{\text{sound}}$ is differentiated through the acoustic model and the contact description to the
finger points, and from there to the joints with the kinematic Jacobians. Because a person can demonstrate from a side the
robot cannot reach from, the planner first turns the motion reference as a whole about the vertical, in steps of
45\,deg, and keeps the turn the arm follows best.

\subsection{Refinement in physics}
\label{sec:physics}
The gradient plan is kinematic: it assumes that every commanded pose is reached and that nothing pushes back, and
because the acoustic model was trained on camera measurements, a motion can satisfy it without closing the last
millimeters to the surface. We therefore refine the plan in a physics simulator in which arm, skin, nails, table, pad
and objects collide and the joints are driven by position servos, with the arm's gains and limits read from the real
arm. A sampling-based predictive controller (MPPI) \cite{williams2017itmpc} perturbs the commands of all joints around
the plan: it simulates 256 variations over the next 12 frames, applies two frames of their cost-weighted average and
plans again; the exponential weights are scaled by the spread of the sampled costs instead of a fixed temperature. The cost charges a missed strike (the finger that made it must touch within one frame of $t_i$, with the
demonstrated surface first), contact in the quiet intervals, pressing forces above a cap and distance from the plan,
and includes the same sound error, now evaluated on the simulated motion and counted for a finger only while the
simulator reports its contact. The result is the command sequence for the servos.

\section{Preliminary Results and Planned Experiments}
\label{sec:eval}

\begin{figure}[t]
\centering
\includegraphics[width=0.54\linewidth]{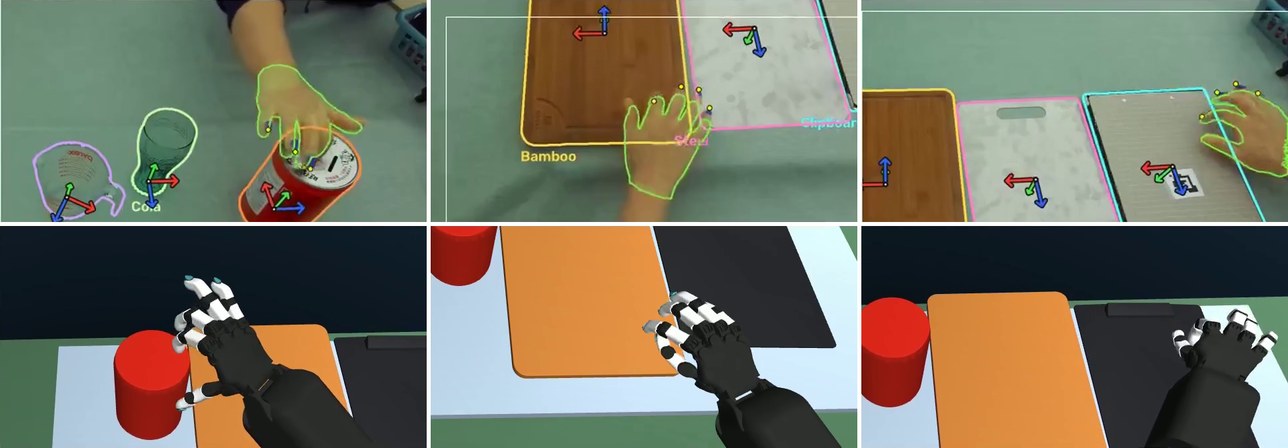}\hfill
\includegraphics[width=0.44\linewidth]{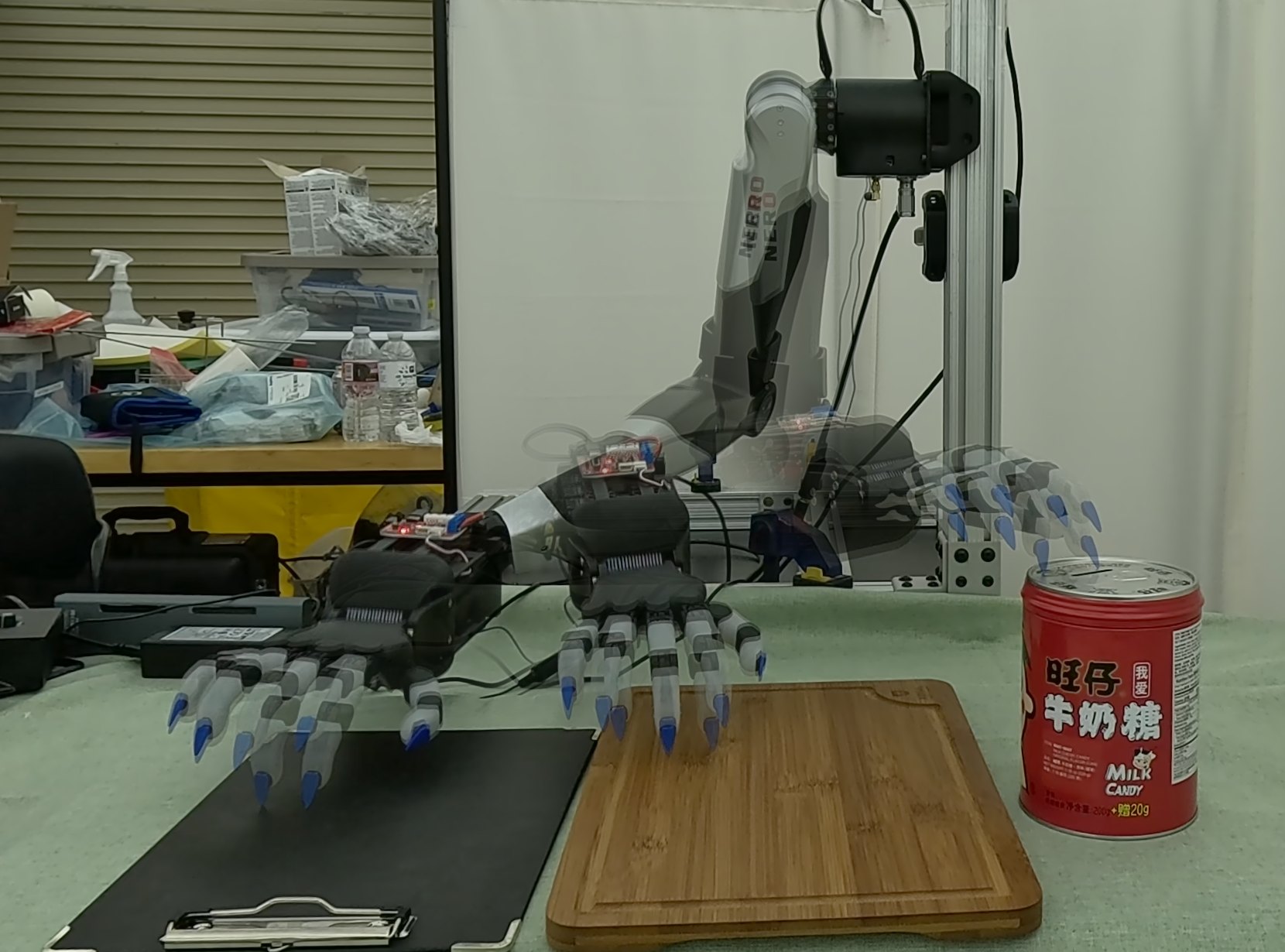}
\caption{One demonstration sequence on three objects at a new layout. Left, top: the source clips with the tracked hand
and objects. Left, bottom: the robot after refinement in simulation, from the same camera. Right: the same sequence on
the real arm and hand, three poses overlaid.}
\label{fig:demo}
\end{figure}

\noindent\textbf{Setup.} Except for the hardware sequence in Fig.~\ref{fig:demo}, the results are from the physics simulator of Section~\ref{sec:physics}, with commands at
30\,Hz; the stiffness of the hand servos is an estimate. Unless stated otherwise the robot wears the 12\,mm nails, 10\,mm shorter than the
demonstrator's. For every demonstrated strike we ask whether the robot makes \emph{contact} and whether the
\emph{demonstrated part} of the finger makes it. The sound of the simulated contacts
is predicted by a second acoustic model, a separate training run that the planner never used, and compared with the
recording: the correlation of the loudness over time (\emph{loudness match}) and the error of the band spectrum
(\emph{tone error}). The test demonstrations are
25 blocks of 20\,s with clicks and taps that were held out from the acoustic model, three clips replayed with the
objects at new places, which overlap in part with the model's training data (630 strikes together), and four
held-out blocks with 43 knocks.

\begin{table}[t]
\caption{Acoustic model against the recordings. Loud.: loudness match. Taps: share of taps found within 42\,ms (F1).
Tone: error of the band spectrum where there is sound.}
\label{tab:model}
\centering
\small\setlength{\tabcolsep}{3.5pt}
\begin{tabular}{llccc}
\hline
Test data & Signature & Loud. & Taps & Tone\\
\hline
8 training objects, & own & 0.81 & 0.79 & 4.7\,dB\\
held-out blocks & none$^\dagger$ & 0.76 & 0.80 & 5.7\,dB\\
 & wrong object$^\dagger$ & 0.73 & 0.79 & 6.2\,dB\\
\hline
6 unseen objects & 20 taps & 0.75 & 0.84 & 5.2\,dB\\
 & none & 0.74 & 0.84 & 5.8\,dB\\
 & wrong object & 0.68 & 0.77 & 6.6\,dB\\
\hline
297 unseen simulated & 5 taps & 0.75 & 0.74 & 6.4\,dB\\
objects$^\ddagger$ & none & 0.49 & 0.52 & 9.1\,dB\\
\hline
\multicolumn{5}{l}{\footnotesize $^\dagger$ earlier model. $^\ddagger$ trained on ObjectFolder~2.0 simulated strikes only.}
\end{tabular}
\end{table}

\noindent\textbf{C1: the acoustic model.} Table~\ref{tab:model} compares the model's prediction, made from
the demonstrator's contact description, with the recording. On held-out blocks of the training objects the loudness
match is 0.81 and the tone error 4.7\,dB; without a signature or with another object's the tone error rises by 1.0 and
1.5\,dB. On six objects that were never trained on, a signature from their first 20 taps gives 0.75 and 5.2\,dB, and
another object's signature 6.6\,dB. Timing and loudness thus carry over to new objects through the contact description
alone, and the signature adds the object's tone. To test the signature on many objects we trained the
model on simulated strikes only, on about 2{,}700 objects derived from ObjectFolder~2.0 \cite{gao2022objectfolder2},
with the hand motion of our recordings; on 297 simulated objects it had not seen, five taps reduce the tone error from
9.1 to 6.4\,dB.

\begin{table}[t]
\caption{What each level of sound information buys: percent of strikes with contact (Con.) and with the demonstrated
finger part (Part), and loudness match (Loud.), for the plan played in physics and after refinement (mean of three
seeds, which differ by at most 2 points on clicks and taps and 11 on knocks).}
\label{tab:ladder}
\centering
\small\setlength{\tabcolsep}{3.2pt}
\begin{tabular}{lcccccc}
\hline
 & \multicolumn{3}{c}{Plan} & \multicolumn{3}{c}{Refined}\\
Objective & Con. & Part & Loud. & Con. & Part & Loud.\\
\hline
\multicolumn{7}{l}{\emph{Clicks and taps (630 strikes)}}\\
Motion only & 5 & 1 & 0.03 & 13 & 7 & 0.09\\
Motion + strike schedule & 67 & 53 & 0.21 & 90 & 78 & 0.35\\
Motion + sound error & 6 & 3 & 0.10 & 47 & 38 & 0.48\\
All & 69 & 55 & 0.32 & 91 & 79 & 0.60\\
\hline
\multicolumn{7}{l}{\emph{Knocks (43 strikes)}}\\
Motion only & 21 & 21 & 0.14 & 2 & 2 & 0.03\\
Motion + strike schedule & 84 & 81 & 0.53 & 53 & 53 & 0.26\\
Motion + sound error & 21 & 16 & 0.16 & 37 & 31 & 0.43\\
All & 88 & 86 & 0.55 & 85 & 85 & 0.69\\
\hline
\end{tabular}
\end{table}

\noindent\textbf{C2 and C3: what the sound adds.} We run the planner and the refinement four times on every test
demonstration, from the same start and with the same placement of the hand, and change only the terms of the
objective: the motion reference alone; motion with the strike schedule; motion with the sound error but no schedule;
and all terms (Table~\ref{tab:ladder}). Following the motion alone almost never makes contact: 5\% of
the strikes in the plan and 13\% after refinement. The strike schedule, which takes its timing from the recording, makes the
contacts happen: 90\% after refinement. The sound error alone does not find the contacts in the gradient plan (6\%)
and finds half of them in physics (47\%), while the fingers touch the objects during 35\% of the quiet time, against
10 to 17\% for the other three. Added to the schedule, the sound error does not change the number of clicks and taps
that make contact (91\% against 90\%), but it makes them sound like the demonstration: the loudness match rises from
0.35 to 0.60 and the tone error falls from 6.4 to 5.9\,dB. For knocks it also adds contacts after refinement: 85\%
of the 43 knocks against 53\%, with no overlap between the seeds. In short, the timing of the sound decides whether a contact is made, and the acoustic
model decides how it is made.

\begin{table}[t]
\caption{Baselines without sound, scored as in Table~\ref{tab:ladder}, on the 11 windows of 6\,s (128 strikes) that
the kinematic baseline fits well. Refined rows are three-seed means. With the two windows it fits poorly, its row is
14 / 9. Rows with 22\,mm nails use 125 strikes.}
\label{tab:baselines}
\centering
\small\setlength{\tabcolsep}{5pt}
\begin{tabular}{lcc}
\hline
Method & Con. & Part\\
\hline
Kinematic baseline & 16 & 9\\
Physics-tracking baseline & 25 & 18\\
\hline
Ours, motion only, plan & 16 & 3\\
Ours, motion only, refined & 21 & 8\\
Ours, plan & 70 & 42\\
Ours, refined & 93 & 59\\
Ours, 22\,mm nails, plan & 71 & 50\\
Ours, 22\,mm nails, refined & 88 & 71\\
\hline
\end{tabular}
\end{table}

\noindent\textbf{Baselines without sound.} We compare with two retargeting methods that use no sound, in an
independent implementation. The \emph{kinematic} baseline fits the robot to the demonstrator's fingertips and palm by
bounded inverse kinematics and plays the result through position actuators in physics. The \emph{physics-tracking}
baseline is our adaptation of the sampling-based retargeting of \cite{paliwal2026doasido} to this arm and hand, with
its optimizer and its reward on fingers, palm and object; it is an adaptation, not a reproduction. Both run on 6\,s
windows of the held-out test demonstrations (clicks and taps on the steel board, the two plates, the tin and the
drinking glass) and are scored on the same strikes by the same rule (Table~\ref{tab:baselines}). The baselines make
contact at 16 and 25\% of the strikes, as our own planner does when it is restricted to the motion reference (16\% in
the plan, 21\% refined); with the sound reference our method makes 93\%. The gain thus comes from the sound reference,
not from a better kinematic retargeter. The physics-tracking baseline also touches the object while the recording is
quiet in 9 of the 11 windows.
The baseline robot wears the demonstrator's 22\,mm nails, so we also ran our method with them: it makes 88\% of the
contacts, and the share made with the demonstrated part rises from 59 to 71\%, whereas on the three clips of
Fig.~\ref{fig:demo} the nail length made no difference. With the 12\,mm nails our robot made many contacts on the
drinking glass with the skin of the fingertip. With the 22\,mm nails the nail strikes rise from 10 to 27 of 28 in one
glass window, where the baselines make at most one, and from 4 to 9 of 12 on the tin (physics-tracking baseline 6). In
the other glass window they do not (2 of 27, and the contacts drop from 25 to 15), and there both baselines strike
with the nail more often than our method, at 10 and 7 strikes, the kinematic one while it pushes the glass by 26\,mm.
The baselines are scored in their own simulation scene and our method in ours; windows on the bamboo board and the
clipboard could not be built with the baseline code, and knocks were not run.

\noindent\textbf{Three objects in one sequence.} Fig.~\ref{fig:demo} shows three demonstration clips (48 nail clicks) retargeted as one motion to where the objects lie now, up to 37\,cm from their recorded
places; the tin was clicked from the far side of the table, so its demonstration is turned to face the robot, and the
click places, timing and sound are kept. On the real arm and hand, motion alone makes 2 of the 48 clicks, the
gradient-based plan 40, and MPPI refinement all 48, 47 with the demonstrated part (loudness match 0.83).

\noindent\textbf{Unseen objects, nail length, scratches.} We ran the same planner and refinement on ten held-out clips
of the six objects of set B, which neither the planning model nor the judging model was trained on, with signatures
from each object's first 20 taps. On the boxes, the book and the tablet (8 clips, 205 strikes) the plan played in
physics reaches 64\% contact, 58\% with the demonstrated part, and a loudness match of 0.35, and the refined motion 76\%,
72\% and 0.62 (mean of three seeds); the motion reference alone makes 1 to 2\%. The two ceramic cups fail (31\% and
12\% after refinement). With a wrong object's signature the contacts are the same (65\% against 66\% on six clips)
and the loudness match is 0.05 lower (0.54 against 0.59), more than the 0.02 between seeds.
The three clips of Fig.~\ref{fig:demo}, retargeted for a robot with the 12, 17 and 22\,mm nails,
keep 46 of 47 scored clicks (one of the 48 shows no tracked finger at the object) with every length and seed; the loudness
match is 0.81 with the 12\,mm nails and 0.73 with the two longer sets. For scratches the schedule holds a finger part
on the surface over the whole stroke; after refinement the demonstrated part is on the surface for 45 to 66\% of the
stroke time on four held-out blocks, with strokes slower than the demonstrator's (0.14 to 0.25\,m/s against 0.32 to
0.50\,m/s) because the arm is held to 30\,deg/s.

\section{Limitations and Conclusion}
\label{sec:conclusion}
\noindent\textbf{Limitations.}
Scratches are reproduced only in part. The demonstrations come from one person in an ordinary indoor room; we have not tested how much the sound still helps
when the recording is noisy.
The hardware test in Fig.~\ref{fig:demo} is this one clicking sequence. The motion is not very fast, and the robot does not switch among clicking, tapping and knocking; that mix is left for later work.

\noindent\textbf{Conclusion.}
For hand skills whose outcome is a sound, following the human hand's motion does not settle the contact: on 630
demonstrated clicks and taps, the robot's finger touched the object at the demonstrated moment for 13\% of them when
it followed the motion alone, and for 91\% with the recorded sound as a second reference. Timing makes the contacts;
the acoustic model makes them sound like the demonstration.

\bibliographystyle{plainnat}
\bibliography{references}

\end{document}